\documentclass[letterpaper, 10 pt, conference]{ieeeconf}  

\IEEEoverridecommandlockouts                              

\usepackage{amsmath}
\usepackage{amssymb}
\usepackage{multirow}
\usepackage{xcolor}
\usepackage{booktabs}
\usepackage{graphicx}

\usepackage[table]{xcolor}
\usepackage{makecell,pifont,multirow,multicol}
\usepackage{colortbl}
\usepackage{caption}
\usepackage{subcaption}
\usepackage{booktabs}
\usepackage{marvosym}
\usepackage{titletoc}

\definecolor{retrospectiongreen}{rgb}{0.231,0.373,0.129}
\definecolor{prospectionblue}{rgb}{0.118,0.220,0.420}
\definecolor{inspectionred}{rgb}{0.420,0.120,0.228}

\def\netName{TriPNav}

\title{\LARGE \bf
\textcolor{retrospectiongreen}{Retrospection}, \textcolor{inspectionred}{Inspection} and \textcolor{prospectionblue}{Prospection}: Holistic Temporal Modeling for Vision-and-Language Navigation}

\author {
    Nan Song\textsuperscript{\rm 1}\quad
    Bozhou Zhang\textsuperscript{\rm 1}\quad
    Xiatian Zhu\textsuperscript{\rm 2}\quad
    Jiankang Deng\textsuperscript{\rm 3}\quad
    Li Zhang\textsuperscript{\rm 1*}\thanks{*Corresponding author (lizhangfd@fudan.edu.cn).}
    \\
    \textsuperscript{\rm 1}School of Data Science, Fudan University\quad
    \textsuperscript{\rm 2}University of Surrey\quad
    \textsuperscript{\rm 3}Imperial College London
    \\
    \vspace{.4em} 
}

\begin{document}

\maketitle
\thispagestyle{empty}
\pagestyle{empty}

\begin{abstract}
In Vision-and-Language Navigation (VLN), an agent is expected to ground language in evolving egocentric observations, while remembering previously observed spatial cues and anticipating how its actions will change future perceptual states. Recent VLM-based navigation policies have improved semantic generalization and continuous control, yet action generation is often conditioned on static historical summaries, leaving temporal modeling across past observations, present goals, and future motion insufficient. We introduce \netName{}, a temporal framework for VLN that enriches a VLM-guided trajectory policy with retrospective and prospective cues. Rather than simply caching historical context, \netName{} retrieves action-relevant evidence from past memory and predicts future representations conditioned on task priors. The policy then generates actions from the triple temporal perspective. This design allows the policy to recover information that is no longer visible and reason about the likely consequences of motion, thereby generating temporally grounded continuous trajectories. Through retrospection, inspection and prospection in the navigation pathway, \netName{} improves robustness and consistency for navigation in continuous environments. Extensive experiments on VLN-CE benchmarks, together with real-world deployment, demonstrate that our method achieves state-of-the-art performance and exhibits promising generalization capability in practical navigation scenarios.
\end{abstract}


\section{Introduction}
\label{sec:introduction}

Vision-and-Language Navigation (VLN) requires an embodied agent to follow natural-language instructions through previously unseen 3D environments~\cite{r2r,rxr}. Since the introduction of instruction-following navigation benchmarks, the field has progressed from discrete graph-based policy~\cite{PREVALENT,vlnbert,HAMT,DuET,navgpt} to more realistic continuous navigation from egocentric observations~\cite{vlnce}. Recent VLM-based navigation agents further improve instruction grounding and scene understanding by leveraging large-scale visual-language pretraining~\cite{NaVid,Uni-NaVid,NaVILA,internvla-n1}. Meanwhile, waypoint and trajectory policies enable smoother continuous control beyond discrete action-token prediction~\cite{Omninav,DualVLN,Abot-n0}. These developments have made VLM-based navigation increasingly capable in long-horizon embodied environments.

VLN remains inherently a streaming decision-making problem: Observations are received sequentially as the embodied agent acts, requiring it to make decisions from partial and evolving egocentric evidence. Recent VLN methods have explored streaming designs to preserve historical context, using sliding-window KV-cache reuse or decoupled implicit memories~\cite{StreamVLN,JanusVLN}. While these mechanisms help recover previously observed landmarks, action generation in existing policies is still largely conditioned on passively cached historical context, without explicitly selecting the past observations most relevant to the current decision. More importantly, they rarely model future visual representations conditioned on the current instruction or task prior, making the policy reactive to the present context rather than predictive about the consequences of motion. As a result, the temporal relationship remains insufficiently modeled, which limits robust trajectory generation in continuous environments.

Addressing this gap, we introduce \netName{}, a temporal modeling framework for VLN through retrospection, inspection and prospection in the action generation pathway. Rather than modeling shallow input-level semantics, \netName{} focuses on improving a VLM-guided trajectory policy. It operates in latent visual token space, where historical observations and future perceptual states can be modeled compactly without reconstructing pixels or maintaining an explicit metric map. Concretely, \netName{} preserves action-relevant evidence from past observations and retrieves it when generating the current action, allowing the policy to use spatial cues that are no longer visible. It also learns a task-conditioned future prediction objective that encourages the model to anticipate future visual states under the current navigation intent. These retrospective and prospective cues jointly condition continuous trajectory generation, enabling the action policy to reason over both accumulated motion context and likely future outcomes, rather than reacting only to the present inspection.

Our contributions are summarized as follows. (i) We formulate VLN action generation from a triple temporal perspective, where past memory, present observation, and future anticipation are jointly considered for continuous control. (ii) We introduce a lightweight latent temporal modeling framework that retrieves action-relevant evidence from historical visual memory and predicts future representations conditioned on task priors. (iii) Our framework demonstrates state-of-the-art performance on VLN-CE benchmarks and exhibits generalization capability in real-world deployment.

\section{Related Work}
\label{sec:related_work}

\begin{figure*}[t!]
\centering
\includegraphics[width=.95\textwidth]{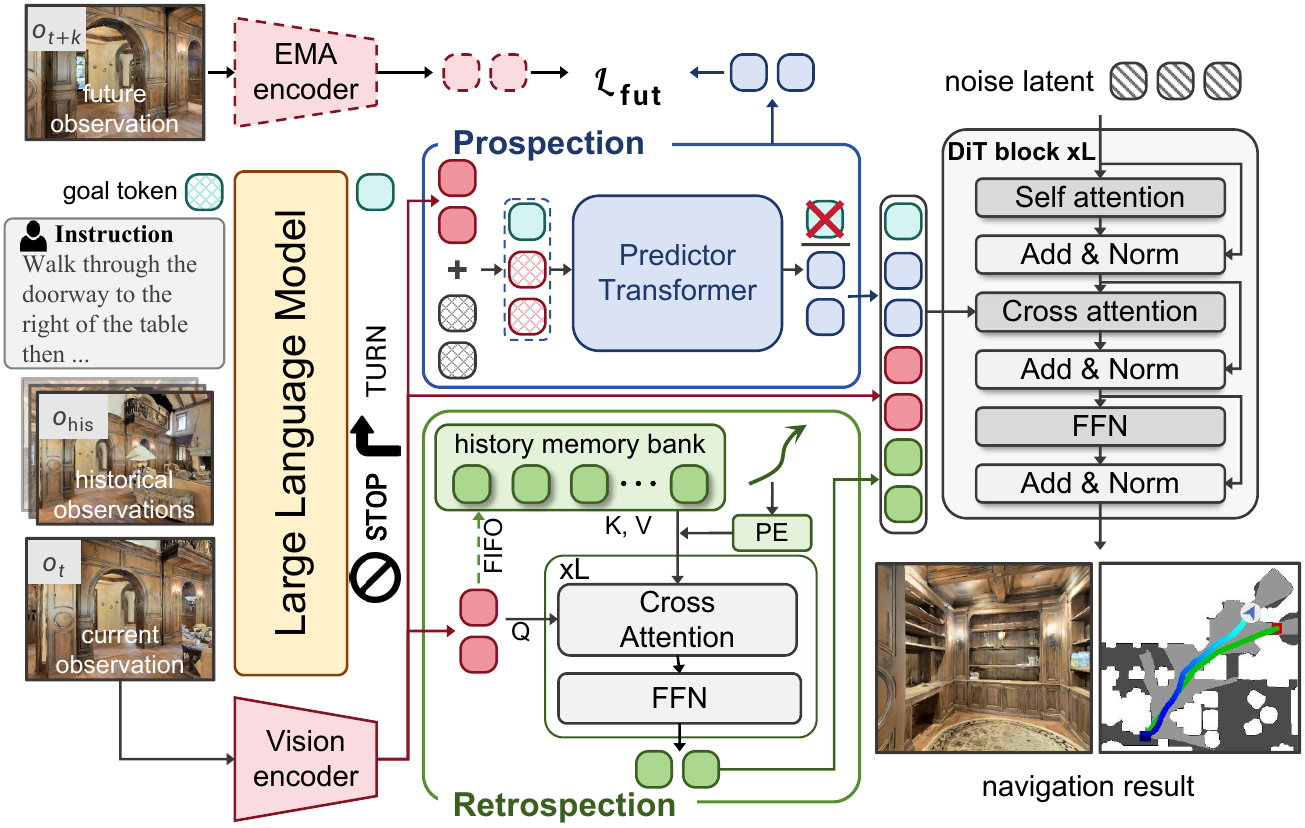}
\caption{
Overview of~\textbf{\netName{}}. For the navigation task, the VLM grounds the instruction and ego-view observations to provide high-level navigation guidance and discrete commands, while an independent visual encoder extracts the \textcolor{inspectionred}{\textbf{current visual representation (Inspection)}} for trajectory generation. The \textcolor{retrospectiongreen}{\textbf{memory-based retrospection}} module retrieves action-relevant evidence from a compact history bank, and the \textcolor{prospectionblue}{\textbf{goal-conditioned prospection}} module anticipates future visual representations according to the navigation intent. These cues are combined as temporal conditioning for a DiT-based flow-matching action head, which generates a continuous short-horizon trajectory.
}
\label{fig:main}
\end{figure*}

\subsection{Vision-and-Language Navigation}

Vision-and-Language Navigation (VLN) requires an embodied agent to understand visual observations and follow natural-language instructions to navigate toward a target location in 3D environments. Prior methods~\cite{r2r, PREVALENT, vlnbert, HAMT, DuET, navgpt, li2026mcnav} mainly formulate VLN as sequential decision making over discrete navigation graphs, while recent studies~\cite{vlnce, vlnpe} have moved toward more realistic continuous environments, where agents must perform long-horizon planning from egocentric observations. To address these challenges, a common strategy~\cite{NaVid, Uni-NaVid, octonav, StreamVLN, JanusVLN, NavFoM, prospect} is to leverage the capabilities of VLMs~\cite{Qwen2_5_VL, InternVL3_5, Gemini_2_5, GPT-5} by representing navigation actions in textual form. Recent methods have further explored sliding-window cache~\cite{StreamVLN, JanusVLN}, auxiliary task learning~\cite{NavForesee, Dual-Anchoring, Nav-R1}, and large-scale pretraining~\cite{NavFoM, internvla-n1, Abot-n0}, significantly expanding the potential of this paradigm. In addition, some studies~\cite{Omninav, internvla-n1, DualVLN} draw inspiration from dual-system architectures, where a slow and deliberative module performs high-level reasoning, while a fast and reactive module handles local perception and action execution. Unlike prior streaming VLN methods, \netName{} explicitly injects both retrieved historical visual tokens and predicted future visual tokens into the continuous trajectory generator. Our work focuses on comprehensive temporal modeling across navigation history and future anticipation through historical memory and future prediction, enabling more temporally grounded and foresighted action selection.

\subsection{Temporal Modeling for Embodied Intelligence}

Temporal modeling has become increasingly important for embodied intelligence, especially in long-horizon tasks where agents must act under partial observability and maintain consistency across continuous interactions. In Vision-Language-Action (VLA) models, one line of work focuses on historical memory: these methods~\cite{pi-mem, memoryvla, ReMem-VLA} equip agents with memory mechanisms to preserve task-relevant perceptual cues from past observations, thereby improving robustness in temporally dependent manipulation tasks. Another line explores future-oriented modeling through World Action Models (WAMs)~\cite{vpp, dreamzero, motus}, which go beyond reactive observation-to-action prediction by forecasting future visual representations of the world. In VLN, several methods~\cite{StreamVLN, JanusVLN} preserve historical visual and spatial representations through sliding-window KV caches. Other approaches enhance model representations through auxiliary future feature prediction~\cite{NavForesee} or joint generation of visual and action representations~\cite{NavMorph}. In contrast, our work explicitly models temporal dynamics at the visual-token level, integrating historical visual token memory and future visual token prediction to provide both retrospective and prospective cues for action decision making.

\section{Method}
\label{sec:method}

\subsection{Model architecture}

Unlike text-only generation approaches~\cite{NaVid, Uni-NaVid, StreamVLN, JanusVLN}, we follow the paradigm of predicting both discrete actions and continuous waypoints~\cite{Omninav, internvla-n1, DualVLN}, which enhances the model's capability for continuous and smooth control. Specifically, the foundation of \netName{} consists of a pretrained VLM for scene understanding and a diffusion-based action head for continuous trajectory generation. We adopt Qwen2.5-VL~\cite{Qwen2_5_VL} as the VLM backbone and adapt it with a coordinate modality to represent pixel-level goals. The VLM takes as input vision tokens, text tokens, and learnable goal tokens. The vision tokens are extracted from a sequence of ego-view RGB images, including the current frame and sampled historical keyframes, while the text tokens are obtained by tokenizing the language instructions for navigation. In addition, learnable goal tokens are introduced to aggregate comprehensive navigation context, serving as high-level guidance for trajectory generation in the action head. The VLM is also responsible for producing direct commands that are difficult for the action head to learn, such as turning and stopping.

The action head converts the high-level navigation representation into an executable short-horizon trajectory. Given the learned goal tokens from VLM backbone and current vision tokens extracted from an independent vision encoder, our proposed retrospection and prospection modules yield retrieved historical tokens and predicted future tokens, respectively. We then concatenate them as the conditioning latents $\mathbf{z}_t$ for trajectory generation:
\begin{equation}
    \mathbf{z}_t = [F_{\rm g}; F_{\rm cur}; F_{\rm his}; F_{\rm fut}].
\end{equation}
This conditioning encourages the trajectory generator to account for both where the agent has been and what future perceptual state it is likely to enter. The target trajectory is represented in the agent-centric coordinate frame as $\mathbf{x}_t = \{(\Delta x_i, \Delta y_i, \Delta \theta_i)\}_{i=1}^{H}$, where each element describes the relative translation and heading change of a future waypoint, and $H$ denotes the prediction horizon. We adopt a flow-matching diffusion formulation to model the distribution of feasible trajectories. During training, Gaussian noise $\boldsymbol{\epsilon}$ is sampled and mixed with the ground-truth trajectory according to a noise level $\sigma_\tau$:
\begin{equation}
    \mathbf{x}_\tau = (1-\sigma_\tau)\mathbf{x}_t + \sigma_\tau \boldsymbol{\epsilon}.
\end{equation}
The noisy trajectory is embedded by an action MLP, augmented with temporal positional embeddings, and passed to a cross-attention DiT conditioned on $\mathbf{z}_t$. A decoder MLP then maps the DiT feature back to the trajectory space to estimate the flow target:
\begin{equation}
    \hat{\mathbf{u}}_\tau = \mathrm{MLP}_{\mathrm{dec}}\left(\mathrm{DiT}(\mathrm{MLP}_{\mathrm{enc}}(\mathbf{x}_\tau) + \mathbf{p}, \tau, \mathbf{z}_t)\right).
\end{equation}
At inference time, the action head starts from random trajectory noise and iteratively denoises it under the same conditioning sequence.

\subsection{Holistic temporal modeling for VLN}

\paragraph{Memory-based historical retrospection}

Long-horizon navigation often requires using visual evidence that is no longer visible in the current egocentric observation. To retain historical context, we maintain a compact visual token memory bank $\mathcal{M}$ with a maximum length $L$ for the trajectory policy. This bank provides a lightweight representation of past observations for online navigation. To retrieve history relevant to the current decision, we use the current vision tokens $F_{\rm cur} \in \mathbb{R}^{N \times d}$ as queries and attend to the stored historical tokens. Since observations from different spatial locations may play different roles, each stored memory token is augmented with a positional embedding $\mathrm{PE}_{\rm m}$ relative to the current agent position. The historical tokens are computed as
\begin{equation}
\begin{split}
    F_{\rm his} =
    \mathrm{CrossAttnBlock}(
        Q=F_{\rm cur},\, \\
        K=F_{\rm m}+ \mathrm{PE}_{\rm m},\,
        V=F_{\rm m}+\mathrm{PE}_{\rm m}),
\end{split}
\end{equation}
where $F_{\rm m}$ denotes past visual tokens extracted from the memory bank. The historical tokens $F_{\rm his}$ have the same token dimension as the current visual tokens and serve as retrospected visual context for action generation. After retrieval, the current vision tokens are appended to the bank following a first-in, first-out (FIFO) mechanism. This module allows the trajectory generator to query historical observations according to the current visual state, instead of relying only on the current view or a static summary of previous frames.

\begin{table*}[tb]
\centering
\begin{tabular}{lccccccc}
\bottomrule[1.5pt]
\multirow{2}{*}{Method} & \multicolumn{3}{c}{Observation}   & \multicolumn{4}{c}{R2R-CE} \\ \cline{2-4} \cline{5-8}
             & RGB  & Pano.  & Depth  & NE ↓ & OSR ↑ & SR ↑ & SPL ↑ \\ \hline
HPN+DN~\cite{waypoint}  &   & \checkmark & \checkmark & 6.31 & 40.0 & 36.0 & 34.0  \\
VLN BERT~\cite{vlnbert}  &   & \checkmark & \checkmark & 5.74 & 53.0 & 44.0 & 39.0  \\
Reborn~\cite{an20221st}           &   & \checkmark & \checkmark & 5.40 & 57.0 & 50.0 & 46.0  \\
Ego$^{2}$-Map~\cite{hong2023learning} &   & \checkmark & \checkmark & 5.54 & 56.0 & 47.0 & 41.0  \\
AO-Planner ~\cite{AO-Planner} &   & \checkmark & \checkmark & 5.55 & 59.0 & 47.0 & 33.0  \\
D3D-VLP~\cite{D3D-VLP} &  & \checkmark & \checkmark & 4.73 & 67.2 & 61.3 & 56.1  \\
ETPNav~\cite{ETPNav}        &   & \checkmark & \checkmark & 4.71 & 65.0 & 57.0 & 49.0  \\
P$^3$Nav~\cite{P-Nav} &   & \checkmark & \checkmark & 4.39 & 69.0 & 62.0 & 52.0 \\
\hline
Seq2Seq ~\cite{vlnce}   & \checkmark &   & \checkmark & 7.77 & 37.0 & 25.0 & 22.0  \\
WS-MGMap ~\cite{WS-MGMap}    & \checkmark &   & \checkmark & 6.28 & 47.0 & 38.0 & 34.0  \\
ETPNav+FF ~\cite{wang2024sim}      & \checkmark &   & \checkmark & 5.95 & 55.8 & 44.9 & 30.4  \\
NaVid-4D~\cite{NaVid-4D}    & \checkmark &   & \checkmark & 5.99 & 55.7 & 43.8 & 37.1 \\
Dynam3D~\cite{Dynam3D}    & \checkmark &   & \checkmark & 5.34 & 62.1 & 52.9 & 45.7 \\
NavMorph~\cite{NavMorph}    & \checkmark &   & \checkmark & 5.75 & 56.9 & 47.9 & 33.2  \\
InternVLA-N1~\cite{internvla-n1}     & \checkmark &   & \checkmark & 4.83 & 63.3 & 58.2 & 54.0 \\
\hline

NaVid~\cite{NaVid}       & \checkmark &   &   & 5.47 & 49.0 & 37.0 & 35.0  \\
Uni-NaVid~\cite{Uni-NaVid}& \checkmark &   &   & 5.58 & 53.3 & 47.0 & 42.7  \\
NaVILA~\cite{NaVILA}     & \checkmark &   &   & 5.22 & 62.5 & 54.0 & 49.0  \\
StreamVLN~\cite{StreamVLN}        & \checkmark &   &   & 5.10 & 64.0 & 55.7 & 50.9  \\
NavFoM~\cite{NavFoM}   & \checkmark &   &   & 5.01 & 64.9 & 56.2 & 51.2  \\
DecoVLN~\cite{DecoVLN}     & \checkmark &   &   & 5.01 & 63.5 & 56.3 & 50.5 \\
JanusVLN~\cite{JanusVLN}& \checkmark &   &   & 4.78 & 65.2 & 60.5 & 56.8  \\
DualVLN~\cite{DualVLN}                & \checkmark &   &   & \underline{4.05} & 70.7 & \underline{64.3} & \underline{58.5}  \\
EfficientVLN~\cite{Efficient-VLN}   & \checkmark &   &   & 4.18 & \textbf{73.7} & 64.2 & 55.9  \\
\rowcolor{gray!20}
\netName{}                 & \checkmark &   & & \textbf{3.94} & \underline{71.8} & \textbf{64.9} & \textbf{60.1}  \\
\bottomrule[1.5pt]
\end{tabular}
\caption{Comparison with SOTA methods on the Val-Unseen split for R2R-CE. The best and second-best results are highlighted in \textbf{bold} and \underline{underline}, respectively.}
\label{tab:r2r}
\end{table*}

\begin{table*}[t]
\centering

\begin{tabular}{lccccccc}
\bottomrule[1.5pt]
Method      & S.RGB     & Pano. & Depth     & NE $\downarrow$ & SR $\uparrow$ & SPL $\uparrow$ & nDTW $\uparrow$ \\ \hline
VLN BERT~\cite{vlnbert}  &   & \checkmark & \checkmark & 8.98    & 27.0  & 22.6   & 46.7    \\
Reborn ~\cite{an20221st}  &   & \checkmark & \checkmark & 5.98    & 48.6  & 42.0   & 63.3    \\
AO-Planner~\cite{AO-Planner} &   & \checkmark & \checkmark & 7.06    & 43.3  & 30.5   & 50.1    \\
ETPNav~\cite{ETPNav}    &   & \checkmark & \checkmark & 5.64    & 54.7  & 44.8   & 61.9    \\
P$^3$Nav~\cite{P-Nav} &   & \checkmark & \checkmark & 5.42 & 58.0 & 47.9 & 64.3 \\
\hline
Uni-NaVid~\cite{Uni-NaVid}    & \checkmark &   &   & 6.24    & 48.7  & 40.9   & -   \\
NaVILA~\cite{NaVILA} & \checkmark &   &   & 6.77    & 49.3  & 44.0   & 58.8    \\
NavFoM~\cite{NavFoM}  & \checkmark &   &   & 5.51    & 57.4  & 49.4   & 60.2    \\
JanusVLN~\cite{JanusVLN}    & \checkmark &    &    & 6.06    & 56.2  & 47.5   & 62.1    \\
StreamVLN~\cite{StreamVLN}    & \checkmark &   &   & 6.16    & 51.8  & 45.0   & 61.9    \\
DecoVLN~\cite{DecoVLN} & \checkmark &   &   & 5.73 & 54.2 & 46.3 & 63.5  \\
DualVLN~\cite{DualVLN}      & \checkmark &   &  &   4.58 & 61.4 & 51.8  & \textbf{70.0} \\
\rowcolor{gray!20}
\netName{}            & \checkmark &   &  & \textbf{4.41} & \textbf{63.2} & \textbf{52.3} & 69.2  \\
\bottomrule[1.5pt]
\end{tabular}
\caption{Comparison with SOTA methods on RxR-CE Val-Unseen split. The best results are highlighted in \textbf{bold}.}
\label{tab:rxr}
\end{table*}

\paragraph{Goal-conditioned future prospection}

While historical memory provides retrospective evidence, navigation also requires anticipating how the visual state will evolve after the agent moves. We therefore introduce a goal-conditioned future visual prediction objective in latent space. Specifically, we employ a set of learnable future queries $F_{\rm q} \in \mathbb{R}^{N \times d}$, which are used to query task-relevant future visual representations. Rather than predicting future tokens from scratch, we add learnable future queries to the current visual tokens, encouraging the predictor to model task-relevant visual changes. Hence, given the current visual tokens $F_{\rm cur}$ and the VLM-derived navigation goal tokens $F_{\rm g}$, we first inject the current visual state into the future queries and then use a Transformer to predict the visual tokens of the $k$-step future state:
\begin{equation}
    [\tilde{F}_{\rm g}; F_{\rm fut}] =
    \mathrm{Transformer}\left([F_{\rm g}; F_{\rm q} + F_{\rm cur}]\right),
\end{equation}
where $\tilde{F}_{\rm g}$ denotes the transformed goal-token features and $F_{\rm fut}$ denotes the predicted future visual tokens. Notably, since the future observation is not only determined by the current image alone, but depends on the navigation intent and task prior encoded by the VLM, conditioning on $F_{\rm g}$ is necessary.

This token prediction design keeps the objective aligned with the representation consumed by the action head and avoids the cost of pixel-level reconstruction. To ensure the accuracy of prediction, we introduce additional explicit supervision to enforce feature alignment. During training, the $k$-th future frame observation in the trajectory is encoded by the same visual encoder, producing target tokens $F_{t+k}$. The future prediction loss is defined as
\begin{equation}
    \label{eq:future_loss}
    \mathcal{L}_{\mathrm{fut}} =
    \left\|
        F_{\rm fut}
        -
        \operatorname{sg}(F_{t+k})
    \right\|_2^2 ,
\end{equation}
where $\operatorname{sg}(\cdot)$ denotes stop-gradient operation. Moreover, the continuously updated visual encoder may produce unstable supervision signals during training, which can lead to training degradation. To mitigate this issue, we generate the target tokens using an exponential-moving-average (EMA) copy of the visual memory encoder, thereby providing stable prediction targets.

\subsection{Training objectives}
\label{subsec:training_objectives}

We train \netName{} in two stages, following the common practice~\cite{internvla-n1, DualVLN} of first acquiring high-level navigation grounding and then learning continuous action generation.

In the language stage, we adapt the VLM backbone to produce high-level textual navigation outputs, including pixel-goal coordinates and direct discrete commands such as \texttt{STOP} and \texttt{TURN}. Given the instruction, sampled historical observations, and the current view, the model is supervised with the standard autoregressive language modeling objective. This stage teaches the VLM to ground the instruction in visual observations and to produce high-level navigation guidance that will later condition trajectory generation.

In the action stage, we initialize from the VLM and train the continuous trajectory policy together with the temporal modules. The VLM backbone is kept fixed, while the action head, visual components, and future prediction module are optimized. The trajectory action head is trained with the flow-matching objective
\begin{equation}
    \label{eq:traj_loss}
    \mathcal{L}_{\mathrm{traj}} =
    \left\|
    \hat{\mathbf{u}}_\tau - (\boldsymbol{\epsilon} - \mathbf{x}_t)
    \right\|_2^2 .
\end{equation}
The future predictor is trained with the latent prediction loss in Eq.~\ref{eq:future_loss}. The overall action objective is
\begin{equation}
    \mathcal{L}_{\mathrm{action}}
    =
    \mathcal{L}_{\mathrm{traj}}
    +
    \lambda_{\mathrm{fut}}
    \mathcal{L}_{\mathrm{fut}},
\end{equation}
where $\lambda_{\mathrm{fut}}$ balances action imitation and future visual prediction. This two-stage design separates semantic navigation grounding from temporally grounded action learning, while still allowing the final policy to generate continuous trajectories conditioned on past observations, present guidance, and predicted future visual states.

\section{Experiments}
\label{sec:experiments}

\subsection{Experimental Setup}
\label{subsec:exp_setup}

\paragraph{Datasets and metrics}
We evaluate \netName{} on VLN-CE benchmarks~\cite{vlnce} built in Habitat~\cite{Habitat}. The evaluation splits include instruction-following navigation on R2R~\cite{r2r} and RxR~\cite{rxr}, where the agent receives egocentric RGB observations and executes low-level actions in continuous 3D environments. For training, we use trajectory data constructed from VLN datasets, including R2R, RxR, and ScaleVLN~\cite{scalevln} trajectories. We report standard navigation metrics: Navigation Error (NE), Success Rate (SR), Success weighted by Path Length (SPL), and Oracle Success Rate (OSR). An episode is considered successful if the final position is within 3 meters of the goal. For RxR-CE, we additionally report normalized Dynamic Time Warping (nDTW), which measures path fidelity to the reference trajectory.

\paragraph{Implementation details}
We use Qwen2.5-VL-7B~\cite{Qwen2_5_VL} as the VLM backbone and train \netName{} with the two-stage procedure in Sec.~\ref{subsec:training_objectives}. RGB observations are resized to $384 \times 384$, and the VLM receives up to 8 uniformly sampled historical observations. The action head predicts 32 relative poses in the agent-centric frame. We set the memory bank length to 8, the future prediction loss weight to 1.0, and the EMA decay for future targets to 0.999. Models are trained with bfloat16 precision and AdamW. During evaluation, continuous trajectories are converted into executable low-level actions, while the VLM handles high-level termination such as \texttt{STOP}.

\paragraph{Real-world settings}
We deploy \netName{} on a Unitree Go2 quadruped robot equipped with an Intel RealSense camera mounted above the robot head for egocentric image acquisition. The robot-side system collects camera observations and odometry through ROS, and sends the captured images to a remote inference server with an NVIDIA RTX 4090 GPU, achieving an inference latency of approximately 150 ms. For trajectory execution, the robot-side client transforms the predicted trajectory into the world frame using the synchronized odometry and tracks it with a model predictive controller. The resulting linear and yaw velocity commands are published as ROS twist messages, then executed by the Go2 low-level motion interface.

\subsection{Main Results}
\label{subsec:main_results}

\begin{table}[t]

\centering
\begin{tabular}{lcccc}
\toprule
& \multicolumn{2}{c}{Home} & \multicolumn{2}{c}{Commercial} \\
\cmidrule(lr){2-3} \cmidrule(lr){4-5}
Method & SR $\uparrow$ & SPL $\uparrow$ & SR $\uparrow$ & SPL $\uparrow$ \\
\midrule
NavDP~\cite{NavDP} & 60.3 & 54.7 & 74.1 & 70.5  \\
baseline  & 57.7 & 52.5 & 72.7 & 68.8 \\
+ Retrospection &  60.4 & 55.2 & 74.3 & 70.2  \\
+ Prospection &  59.5 & 53.9 & 74.0 & 69.6 \\
+ all &  61.8 & 56.2 & 75.0 & 71.1  \\ 
\bottomrule
\end{tabular}
    \caption{Comparison and ablation study on the PointNav benchmark proposed in NavDP.}
    \label{tab:pointnav}
\end{table}

Table~\ref{tab:r2r} compares \netName{} with prior methods on the R2R-CE Val-Unseen split. \netName{} achieves the strongest overall performance among the compared methods, obtaining the best navigation error, success rate, and path efficiency while remaining competitive on oracle success. Compared with the strongest RGB-based models DualVLN~\cite{DualVLN} and EfficientVLN~\cite{Efficient-VLN}, \netName{} improves both final success and trajectory efficiency, showing that the proposed temporal modeling benefits action execution beyond high-level visual-language grounding. Table~\ref{tab:rxr} further evaluates \netName{} on the more challenging RxR-CE Val-Unseen split. The same trend holds under longer and more linguistically diverse instructions. \netName{} achieves the best results on the main success-oriented metrics and remains competitive in path-fidelity evaluation. This suggests that the proposed temporal cues improve robustness across different instruction styles and trajectory lengths.

To further isolate the effectiveness of the proposed temporal modeling from high-level vision-language reasoning, we evaluate the action expert independently on the PointNav benchmark. As shown in Table~\ref{tab:pointnav}, incorporating either retrospective or prospective cues consistently improves navigation performance, with retrospection providing particularly strong gains in both success rate and path efficiency. Combining both modules yields the best performance, reaching 61.8/56.2 SR/SPL on Home and 75.0/71.1 on Commercial, corresponding to improvements of 4.1/3.7 and 2.3/2.3 points over the baseline, respectively. The full model also outperforms NavDP~\cite{NavDP} across all four metrics. These results demonstrate that the proposed temporal mechanisms improve the intrinsic navigation and action-execution capability of the action expert, rather than merely benefiting from high-level language-conditioned reasoning.

In addition, we conduct repeated trials on the two tasks discussed in Section~\ref{subsec:qualitative}: TriPNav achieves 8/10 vs. 5/10 for DualVLN on the short-horizon task, and 3/5 vs. 2/5 on the long-horizon task, providing additional quantitative evidence of real-world effectiveness.

\subsection{Ablation Studies}
\label{subsec:ablation}

\begin{table}[t!]
    \centering
    \begin{tabular}{ccc|cccc}
       \bottomrule[1.5pt]
         Aux. & Future & Historical & \multirow{2}{*}{NE ↓} & \multirow{2}{*}{OSR ↑} & \multirow{2}{*}{SR ↑} & \multirow{2}{*}{SPL ↑}\\
         only & tokens & tokens &&&&\\
         \hline
          
          &  &  & 4.14 & 69.6 & 63.6 & 58.1 \\ 
        \checkmark &  &  & 4.09 & 70.4 & 63.6 & 58.5 \\
         \checkmark & \checkmark &  & 4.01 & 71.1 & 64.1 & 59.0\\
         &  & \checkmark & 3.99 & 70.8 & 64.4 & 59.3 \\
        \rowcolor{gray!20}
         \checkmark & \checkmark & \checkmark & 3.94 & 71.8 & 64.9 & 60.1 \\
        \bottomrule[1.5pt]
    \end{tabular}
    \caption{Ablation study on the core components of \netName{} on the R2R-CE Val-Unseen split. ``Aux. only'' indicates that the future prediction loss is used only as auxiliary supervision. ``Future tokens'' and ``Historical tokens'' denote the use of predicted future visual tokens and retrieved historical memory tokens, respectively.}
    \label{tab:ab_main}
\end{table}

\begin{figure*}[t!]
\centering
\includegraphics[width=.99\textwidth]{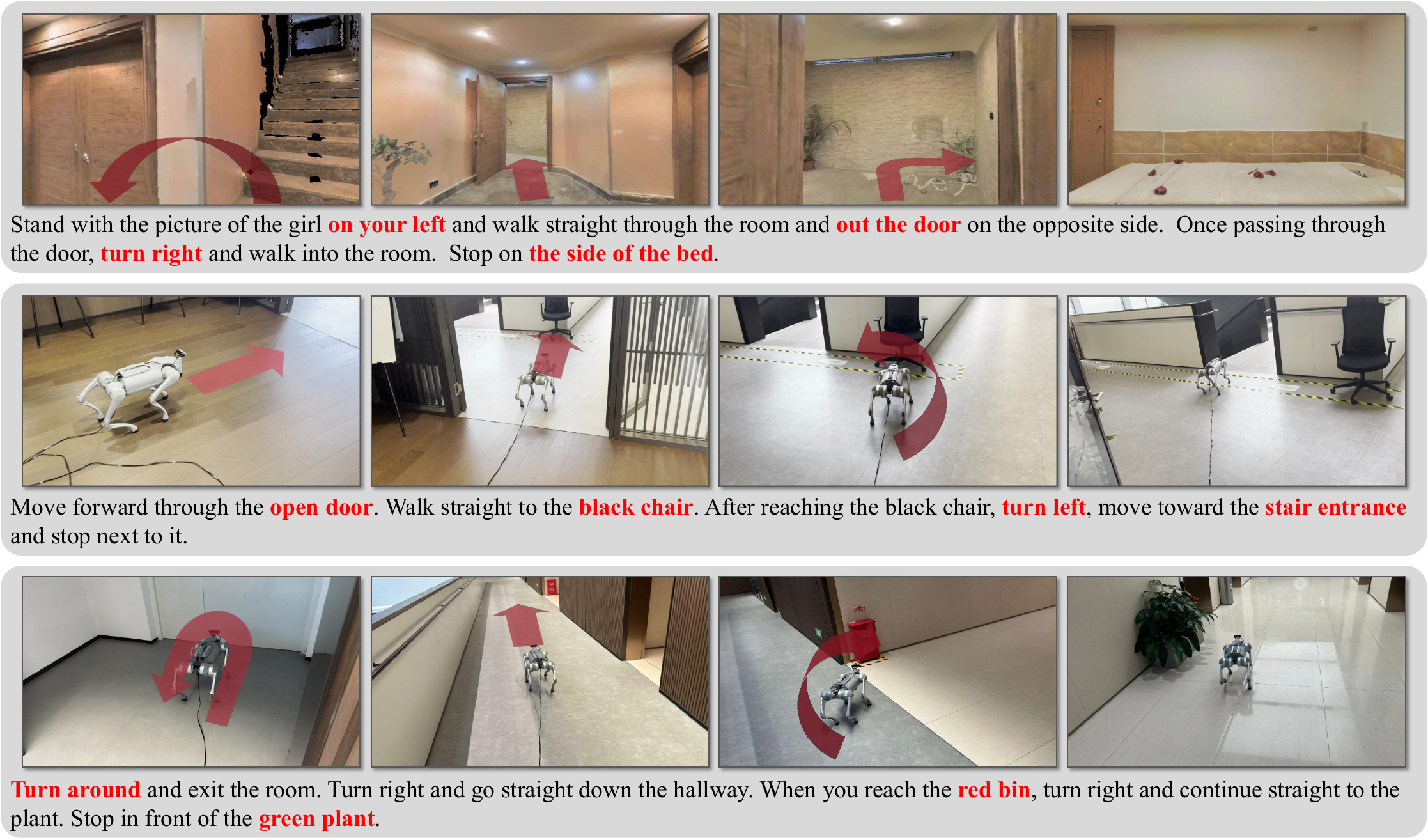}
\caption{Qualitative results of \netName{} in both simulator and real-world environments. The top example corresponds to a simulator scenario, while the remaining examples are from office deployment. Our model exhibits strong generalization performance across diverse VLN tasks, demonstrating its robustness to real-world disturbances.
}
\label{fig:vis}
\end{figure*}

\paragraph{Effect of the main components}
Table~\ref{tab:ab_main} studies the contribution of the main temporal components in \netName{} on R2R-CE Val-Unseen. Adding the future prediction objective alone brings a modest improvement, suggesting that latent future supervision regularizes the action representation even before the predicted tokens are directly used by the policy. When predicted future tokens are exposed to the action head as prospective context, the improvement becomes more consistent. This indicates that anticipated visual representations provide useful cues about likely perceptual transitions after motion. In parallel, using historical memory tokens also improves performance, showing that retrieved past observations help recover spatial evidence that may no longer be visible in the current egocentric view. Combining historical retrospection and future prospection yields the best overall result. The complementary gains support our design choice that history tokens strengthen access to previously observed evidence, while future tokens encourage the trajectory generator to account for the expected consequences of motion.

\paragraph{Effect of the predicted future frame}
The prediction horizon controls how far the future predictor is encouraged to anticipate. Predicting the immediate next frame ($k=1$) gives the best NE and SPL among the tested horizons, indicating that short-term latent prediction is well aligned with local trajectory generation. Increasing the horizon to $k=3$ improves OSR and SR, suggesting that a moderately farther target can provide stronger semantic anticipation, but it slightly reduces path efficiency. When the horizon is extended to $k=5$, all metrics degrade, which indicates that distant future visual tokens become harder to predict reliably and may introduce noisy prospective context for short-horizon control.

\begin{table}[t]
\centering
\label{tab:app_temporal_ablation}
\setlength{\tabcolsep}{5pt}
{\begin{tabular}{lcccc}
\toprule
Variant & NE $\downarrow$ & OSR $\uparrow$ & SR $\uparrow$ & SPL $\uparrow$ \\
\midrule
Future frame $k=1$ (default) & 4.01 & 71.1 & 64.1 & 59.0 \\
Future frame $k=3$ & 4.06 & 71.8 & 65.2 & 58.9 \\
Future frame $k=5$ & 4.17 & 70.3 & 64.0 & 58.4 \\
w/o EMA target & 4.58 & 65.7 & 58.3 & 54.9 \\
w/ EMA target (default) & 4.01 & 71.1 & 64.1 & 59.0 \\
\bottomrule
\end{tabular}}
\caption{Ablations on the future prediction design.}
\end{table}

\paragraph{Effect of EMA future targets}
The future predictor is trained against visual tokens produced by the action-side visual encoder. Since this encoder is optimized together with the action head, direct online targets can shift during training. Without EMA targets, performance drops substantially from 64.1 SR to 58.3 SR and from 59.0 SPL to 54.9 SPL. This confirms that a moving online target is unstable for latent prediction, while EMA targets provide a smoother and more reliable supervision signal.

\subsection{Qualitative Analysis}
\label{subsec:qualitative}

\begin{figure*}[t!]
\centering
\includegraphics[width=.95\textwidth]{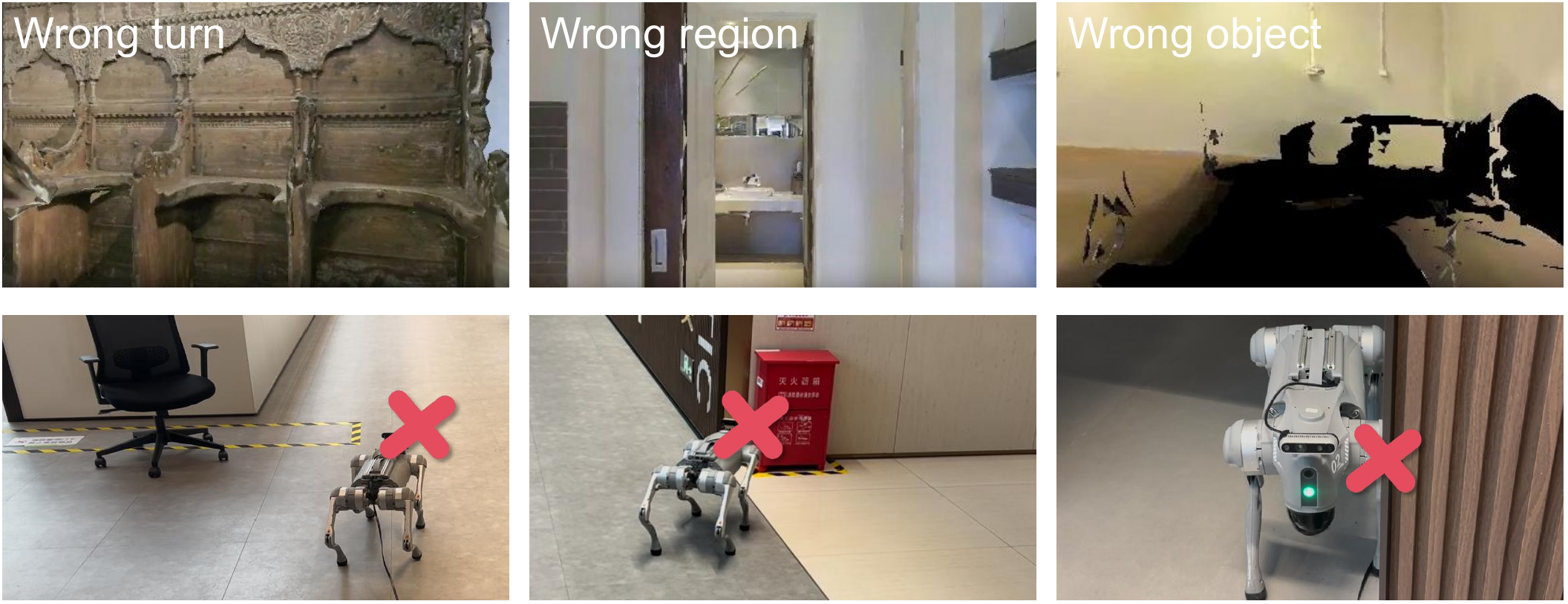}
\caption{\textbf{Failure cases.} Representative failure cases in simulation and real-world deployment. These examples illustrate typical remaining errors, including incorrect high-level grounding, premature turning around visually ambiguous landmarks, and accumulated execution drift during continuous control.}
\label{fig:app_failure_case}
\end{figure*}

Figure~\ref{fig:vis} presents qualitative rollouts in both simulation and real-world deployment. We focus on whether the policy can translate long natural-language instructions into temporally coherent motion under changing egocentric observations. In the simulator example, the rollout shows that \netName{} maintains progress across room transitions and generates continuous waypoints aligned with the doorway and final stopping region. The real-world examples further evaluate the policy under camera noise (such as overexposure), clutter, and actuation errors. We showcase two tasks that respectively demonstrate goal seeking and long-horizon motion. These cases suggest that the proposed temporal context helps better maintain temporal motion continuity and encourages anticipatory turns before the next target becomes central in the camera. Overall, the qualitative results complement the quantitative gains by showing that \netName{} generates smooth and goal-consistent trajectories across both simulated and physical navigation scenes.

We also provide some failure cases as shown in Figure~\ref{fig:app_failure_case}. One common failure mode occurs when the instruction refers to an object or region that is only partially visible or located outside the current field of view. In such cases, the VLM may select an inaccurate pixel goal, causing the trajectory head to generate a locally plausible but globally incorrect motion. In real-world deployment, failures may also arise from camera exposure changes, motion blur, and field-of-view limitation. These errors can accumulate across repeated planning and control cycles, shifting the robot away from the visual state expected by the model. Overall, these qualitative failures indicate that the proposed temporal modeling improves local consistency but does not fully solve high-level ambiguity resolution and long-range spatial recovery.

\section{Conclusion}
\label{sec:conclusion}

We introduced \netName{}, a temporal framework for Vision-and-Language Navigation that enriches a VLM-guided trajectory policy with past, present, and future cues. By retrieving action-relevant historical evidence and anticipating future visual representations conditioned on navigation intent, \netName{} provides the action head with a more complete temporal context for continuous control. Experiments on VLN-CE benchmarks show that this design improves navigation over strong baselines, while ablation studies confirm that historical retrospection and future prospection contribute complementary benefits. Real-world deployment on a quadruped robot further demonstrates the practicality of the proposed trajectory generation pipeline.

{\bf Limitations and future work:}
\netName{} models temporal context in latent visual-token space and does not explicitly build a metric map or perform global route planning. Therefore, it may still be limited in scenarios requiring very long-range reasoning or recovery from large localization drift.
In addition,integrating retrospective memory and prospective prediction into the language-model component, together with more structured long-term memory beyond short-horizon latent transitions, is a promising direction for future work.










\bibliographystyle{IEEEtran}
\bibliography{IEEEabrv}

\end{document}